\documentclass[10pt,lettersize,journal]{IEEEtran}
\IEEEoverridecommandlockouts
\usepackage{cite}
\usepackage{booktabs}
\usepackage{adjustbox}
\usepackage{amsmath}
\usepackage{graphicx}
\usepackage{textcomp}
\usepackage{csquotes}
\usepackage{adjustbox}
\usepackage{hyperref}
\usepackage{multirow}
\usepackage{titlesec}
\usepackage{subcaption}
\usepackage{makecell}
\usepackage{graphicx}
\usepackage{xcolor} 
\usepackage{amssymb}
\usepackage{makecell}
\usepackage{orcidlink}
\usepackage[ruled,vlined]{algorithm2e}
\usepackage{algpseudocode}
\usepackage{times}
\usepackage[margin=0.8in]{geometry}
\usepackage{lipsum}
\usepackage{multicol}
\usepackage[table]{xcolor}
\usepackage{soul}
\usepackage{gensymb}
\usepackage{float}
\usepackage{authblk}
\usepackage{orcidlink}
\usepackage{array}
\usepackage[numbers,sort&compress]{natbib}
\usepackage{todonotes}
\usepackage{url}
\usepackage{gensymb}
\usepackage{bm}
\usepackage{etoolbox}
\usepackage{adjustbox}
\usepackage{tabularx}

\definecolor{columbiablue}{rgb}{0.61, 0.87, 1.0}
\titlespacing{\subsubsection}{0pt}{0pt}{1pt}

\newcounter{algsubstate}

\newlength\myindent
\titleformat{\paragraph}
{\normalfont\normalsize\bfseries}{\theparagraph}{1em}{}
\titlespacing*{\paragraph}
{0pt}{3.25ex plus 1ex minus .2ex}{1.5ex plus .2ex}

\begin{document}
\title{QR-DOV: A DeepONet-Aided Unscented Kalman Filter for Quadrupedal Robot Navigation }
\author{Gal~Versano  \orcidlink{0009-0007-7766-2511},
        and~Itzik~Klein \orcidlink{0000-0001-7846-0654} ~\IEEEmembership{Senior Member,~IEEE}
        \thanks{G. Versano and I. Klein are with the Autonomous Navigation and Sensor Fusion Lab, Hatter Department of Marine Technologies, Charney School of Marine Sciences, University of Haifa, Israel.}}
\maketitle

\begin{abstract}
Legged robots often operate in environments where GNSS is unavailable (such as indoors or underground) and where other sensors, such as cameras and LiDAR, suffer from degraded performance due to challenging operational conditions (e.g., darkness, dust, or high dynamics). Under these conditions, navigation relies solely on inertial sensors and leg odometry. In the latter, velocity measurements are corrupted by contact detection errors, foot deformation, and kinematic model inaccuracies, causing position error to accumulate with traveled distance. To enhance leg odometry performance, we propose QR-DOV, a DeepONet-aided framework that provides velocity updates to the navigation unscented Kalman filter without using external sensors.  The branch network encodes a window of joint states, foot contacts, and inertial measurements, and the trunk network encodes the time within the window, so the network represents the body velocity as a continuous function of time. The network is trained with a window-end Sobolev loss, which matches both the velocity and its acceleration at the end of the window, and a velocity constraint sets the lateral and vertical velocities to zero when they are small. To further improve the performance, we employ velocity constraints.  We evaluate our approach on two different datasets, with over 244 minutes and 5.6km of real-world recordings, using cross-validation in which the test data are never seen during training. Our approach reduces the position error by 43.9\% compared with leg odometry and by 26.5\% compared with a learning-based neural measurement network. These results show that by removing the dependency on external perception, our approach preserves navigational reliability under severe environmental degradation, where standard sensing pipelines become unreliable. 
\end{abstract}


\section{Introduction}\label{intro_sec}
\noindent Quadrupedal robots can traverse terrain that is difficult for wheeled and tracked platforms, such as stairs, rubble, steep slopes, and loose soil
\cite{biswal2021development}. Recent advances in learning-based locomotion have
enabled quadrupedal robots to walk robustly in natural and urban environments
\cite{miki2022learning}, and they are now deployed for industrial inspection,
search-and-rescue, and underground exploration \cite{tranzatto2022cerberus,eich2008versatile,bellicoso2018advances}.
\noindent To complete navigation tasks, a legged robot requires reliable, accurate,
and continuous estimate of its position, velocity, and orientation. Most quadruped robots are equipped with an inertial navigation system (INS), and external sensors that bound its drift \cite{dudzik2020robust,reinstein2011dead}. As any other platforms, common aiding sensors include the global navigation satellite system (GNSS), cameras, light detection and ranging (LiDAR), and information aiding. \cite{engelsman2023information,cao2022gvins,farrell2008aided,titterton2004strapdown}. However, in real-world scenarios, some underlying assumptions of information-aided systems do not hold, and external sensors may be unavailable. For example, GNSS is unavailable indoors and underground, while cameras and LiDAR degrade in darkness, dust, smoke, and featureless environments. In these conditions, the robot must rely on its proprioceptive sensors including  inertial measurement unit (IMU), joint encoders, and foot contact sensors.


\noindent The most common approach for quadrupedal robots is leg odometry, which computes
the body velocity from the forward kinematics of the legs in contact with the
ground. This velocity is then fused with the IMU, and in some works also with
cameras or LiDAR, using a Kalman filter~\cite{ou2024leg, popescu2026residual}
or factor-graph optimization~\cite{wisth2022vilens, yang2023cerberus}. The accuracy of leg odometry depends on a correct detection of the feet in contact and on accurate
kinematic parameters. In practice, contact detection errors, foot deformation,
kinematic calibration errors, and noise in the joint measurements corrupt the
velocity measurement, and the resulting position error increases with the
distance traveled. Several works improve the leg velocity measurement, for
example, by modeling the foot velocity in a preintegrated factor
\cite{kim2022step} or by calibrating the kinematic parameters online
\cite{yang2023cerberus}, but both rely on a camera.

\noindent Recently, deep learning has emerged in the field of inertial sensing and sensor fusion \cite{cohen2024inertial,chen2024deep, klein2026methodological}. For legged robots, deep learning methods have been used to provide displacement measurements from inertial data, which are then fused with leg odometry \cite{buchanan2022learning}, while a neural-aided velocity network has also been used solely for dead reckoning in pure inertial navigation \cite{versano2026model}. Youm et al. \cite{youm2024legged} proposed a neural measurement network (NMN) that estimates the body velocity from a window of proprioceptive measurements and uses it as a measurement in an invariant extended Kalman filter. These networks give a single estimate for each input window. 
In parallel, operator learning has emerged as a framework for learning mappings between functions. The  DeepONet \cite{lu2021deeponet}, based on the universal approximation theorem for operators \cite{chen1995universal}, learns such mappings with a branch
network that encodes the input function and a trunk network that encodes the
query coordinate, and it was recently applied to underwater velocity
estimation \cite{sahoo2026dvl}.

\noindent In this work, we propose QR-DOV a DeepONet-aided error state unscented Kalman filter (ES-UKF) for navigation of legged robots without using external sensors. The DeepONet branch network encodes a window of joint positions, joint velocities, foot contacts, and IMU measurements, and the trunk network encodes the time within the window, so the network represents the body velocity as a continuous function of time.  Since the filter uses only the velocity at the end of the window, we train the network with a window-end Sobolev loss \cite{czarnecki2017sobolev}, which matches both the velocity and its acceleration over the last samples of the window. In addition, a velocity constraint (VC) sets the lateral and vertical velocities to zero when they are below a predefined threshold, contributing to the reduction of the drift of the robot.

\noindent Our main contribution is the QR-DOV framework which offers:
\begin{enumerate}
    \item \textbf{DeepONet-Aided ES-UKF:}
    An external sensor-free navigation framework for legged robots, in which a DeepONet network estimates the body velocity vector from joint, contact, and inertial measurements. 
    \item \textbf{Window-End Sobolev Loss:}
    We introduce a training loss that matches not only the velocity but also the acceleration at the end of the input window.
    \item \textbf{Velocity Constraint:}
    We add a velocity constraint condition right after the DeepONet output to set the lateral and vertical velocities to zero when they are smaller from a predefined threshold value.
\end{enumerate}
\noindent We evaluate our approach on two quadrupedal robots, ANYmal-D in the GrandTour dataset \cite{frey2026grandtour} and Unitree Go2 in an indoor dataset \cite{go2_dataset}, with over 244 minutes and 5.6km of real world recordings in total. We use cross-validation in which the test trajectories are never seen during training. Overall, our method achieves the lowest average position error on both
datasets, with an average PRMSE improvement of 43.9\% over leg odometry and 26.5\% over NMN. 
These results demonstrate that accurate and reliable navigation of legged robots is achievable using solely onboard proprioceptive sensors, without relying on GNSS, cameras, or LiDAR. Consequently, this capability unlocks autonomous operation in visually degraded or signal-denied environments such as smoke-filled disaster zones, subterranean networks, and featureless terrains, where conventional exteroceptive modalities fail. Ultimately, our approach establishes a robust foundation for deploying legged platforms in high-stakes, real-world missions ranging from search and rescue to hazardous industrial inspection.

\noindent The rest of the paper is organized as follows:
Section~\ref{sec:pro} gives the ES-UKF and leg odometry relevant theory.
Section~\ref{sec:ourpropsal} presents our proposed approach, including the
DeepONet architecture, the window-end Sobolev loss, and the velocity
constraint. Section~\ref{sec:results} presents the datasets and the results. Finally, Section~\ref{sec:conclosuion} gives the conclusions.

\section{Problem Formulation} \label{sec:pro}
leg-odometry velocity and the way it enters the filter as a measurement. 

\subsection{The Error-State UKF} \label{ukf_sec}
\noindent  The nominal state is propagated by the INS mechanization $g(\cdot)$
using the IMU measurements $\mathbf{u}_k$ \cite{barfoot2024state}:
\begin{equation}
  \hat{\mathbf{x}}_{k+1|k} = g(\hat{\mathbf{x}}_{k|k}, \mathbf{u}_k).
  \label{eq:nominal}
\end{equation}
\noindent where $\hat{\mathbf{x}}$ is the nominal state estimate, $k$ is the discrete time step, and $\mathbf{u}_k$ is the IMU input vector at step $k$.

\noindent The UKF estimates the 15 dimensional error-state vector
\begin{equation}
  \delta\mathbf{x} = \left[\,(\delta\mathbf{p}^{n})^{\top},\ (\delta\mathbf{v}^{n})^{\top},\
  (\boldsymbol{\phi}^{n})^{\top},\ \delta\mathbf{b}_{a}^{\top},\ \delta\mathbf{b}_{g}^{\top}\,\right]^{\top}
  \in \mathbb{R}^{15},
  \label{eq:dx}
\end{equation}
\noindent where $\delta\mathbf{p}^{n}$ is the position error expressed in the navigation frame, $\delta\mathbf{v}^{n}$ is the velocity error expressed in the navigation frame, $\boldsymbol{\phi}^{n}$ is the misalignment error, $\delta\mathbf{b}_{a}$ is the accelerometer bias error, and $\delta\mathbf{b}_{g}$ is the gyroscope bias error. 



\noindent The nominal state $\hat{\mathbf{x}}$ is related to the true state $\mathbf{x}$ by $\hat{\mathbf{x}} = \mathbf{x} + \delta\mathbf{x}$, where $\delta\mathbf{x}$ is the error state vector defined in \eqref{eq:dx}. The position, velocity, and bias errors are corrected directly, and the misalignment error $\boldsymbol{\phi}^{n}$ corrects the nominal body to navigation transformation matrix:
\begin{equation}
  \mathbf{R}^{n}_{b} = \left(\mathbf{I}_3 - [\boldsymbol{\phi}^{n}\times]\right)\hat{\mathbf{R}}^{n}_{b},
  \label{eq:att_err}
\end{equation}
\noindent The UKF is based on the unscented transform~\cite{julier2002scaled}, which
approximates the statistics of a random variable passed through a nonlinear function by
propagating a set of sigma points through that function. It consists of the following
steps~\cite{wan2000unscented}:
\subsubsection{Initialization}
\noindent The error state is initialized to zero, $\delta\hat{\mathbf{x}}_{0|0}=\mathbf{0}$,
with covariance $\mathbf{P}_{0|0}$. The sigma-point weights for the mean ($m$) and the
covariance ($c$) are
\begin{align}
  W_0^{(m)} &= \frac{\lambda}{L + \lambda}, \\
  W_0^{(c)} &= \frac{\lambda}{L + \lambda} + (1 - \alpha^2 + \beta), \\
  W_j^{(m)} &= W_j^{(c)} = \frac{1}{2(L + \lambda)}, \quad j = 1, \ldots, 2L,
\end{align}
where $L=15$ is the dimension of the error state and $\lambda = \alpha^2 (L + \kappa) - L$.
The parameters $\alpha$, $\beta$, and $\kappa$ control the spread and weighting of the sigma
points and are treated as hyperparameters. Typical values are $\alpha = 10^{-3}$,
$\kappa = 0$, and, for Gaussian distributions, $\beta = 2$~\cite{nielsen2021ukf}.

\subsubsection{Sigma Points}
\noindent The sigma points are drawn around the error-state estimate as
\begin{align}
  \boldsymbol{\chi}_{0,k} &= \delta\hat{\mathbf{x}}_{k|k}, \\
  \boldsymbol{\chi}_{j,k} &= \delta\hat{\mathbf{x}}_{k|k}
  + \left[\sqrt{(L+\lambda)\mathbf{P}_{k|k}}\right]_j, \quad j = 1, \ldots, L, \\
  \boldsymbol{\chi}_{j,k} &= \delta\hat{\mathbf{x}}_{k|k}
  - \left[\sqrt{(L+\lambda)\mathbf{P}_{k|k}}\right]_{j-L}, \quad j = L+1, \ldots, 2L,
\end{align}
where $[\sqrt{\cdot}]_j$ is the $j$-th column of the lower Cholesky factor.

\subsubsection{Prediction Step}
\noindent The nominal state is propagated by \eqref{eq:nominal}, and each sigma point is
propagated by the error-state model $f(\cdot)$:
\begin{equation}
  \boldsymbol{\chi}_{j,k+1|k} = f(\boldsymbol{\chi}_{j,k}),
  \quad j = 0, \ldots, 2L.
\end{equation}
The predicted error-state mean and covariance are then
\begin{align}
  \delta\hat{\mathbf{x}}_{k+1|k} &= \sum_{j=0}^{2L} W_j^{(m)} \boldsymbol{\chi}_{j,k+1|k}, \\
  \mathbf{P}_{k+1|k} &= \sum_{j=0}^{2L} W_j^{(c)}
  \bigl(\boldsymbol{\chi}_{j,k+1|k} - \delta\hat{\mathbf{x}}_{k+1|k}\bigr)
  \bigl(\boldsymbol{\chi}_{j,k+1|k} - \delta\hat{\mathbf{x}}_{k+1|k}\bigr)^{\top}
  \nonumber\\
  &\quad + \mathbf{Q}_{k+1},
\end{align}
where $\mathbf{Q}_{k+1}$ is the process noise covariance at time step $k+1$.

\subsubsection{Update Step}
\noindent Each predicted sigma point is applied to the nominal state, and the result is
passed through the measurement function $h(\cdot)$:
\begin{equation}
  \boldsymbol{\mathcal{Z}}_{j,k+1|k} = h\bigl(\hat{\mathbf{x}}_{k+1|k}+\boldsymbol{\chi}_{j,k+1|k}\bigr)
  \quad j = 0, \ldots, 2L.
\label{eq:Z}
\end{equation}
The predicted measurement and the innovation covariance are
\begin{align}
  \hat{\mathbf{z}}_{k+1|k} &= \sum_{j=0}^{2L} W_j^{(m)} \boldsymbol{\mathcal{Z}}_{j,k+1|k},
  \label{eq:z_pred}\\
  \mathbf{S}_{k+1} &= \sum_{j=0}^{2L} W_j^{(c)}
  \bigl(\boldsymbol{\mathcal{Z}}_{j,k+1|k} - \hat{\mathbf{z}}_{k+1|k}\bigr)
  \bigl(\boldsymbol{\mathcal{Z}}_{j,k+1|k} - \hat{\mathbf{z}}_{k+1|k}\bigr)^{\top}
  \nonumber\\
  &\quad + \mathbf{R}_{k+1},
  \label{innovation}
\end{align}
where $\mathbf{R}_{k+1}$ is the measurement noise covariance at time step $k+1$. The
cross-covariance between the error state and the measurement is
\begin{align}
  \mathbf{P}_{xz,k+1} &= \sum_{j=0}^{2L} W_j^{(c)}
  \bigl(\boldsymbol{\chi}_{j,k+1|k} - \delta\hat{\mathbf{x}}_{k+1|k}\bigr)
  \nonumber\\
  &\quad \times \bigl(\boldsymbol{\mathcal{Z}}_{j,k+1|k} - \hat{\mathbf{z}}_{k+1|k}\bigr)^{\top}.
  \label{cross_covariance}
\end{align}
The Kalman gain follows from \eqref{innovation} and \eqref{cross_covariance} as
\begin{equation}
  \mathbf{K}_{k+1} = \mathbf{P}_{xz,k+1} \mathbf{S}_{k+1}^{-1}.
  \label{kalman_gain}
\end{equation}
Finally, the error-state mean and covariance are updated with the measurement
$\mathbf{z}_{k+1}$:
\begin{align}
  \delta\hat{\mathbf{x}}_{k+1|k+1} &= \delta\hat{\mathbf{x}}_{k+1|k}
  + \mathbf{K}_{k+1}\bigl(\mathbf{z}_{k+1} - \hat{\mathbf{z}}_{k+1|k}\bigr), \\
  \mathbf{P}_{k+1|k+1} &= \mathbf{P}_{k+1|k}
  - \mathbf{K}_{k+1} \mathbf{S}_{k+1} \mathbf{K}_{k+1}^{\top}.
\end{align}

\subsection{Leg Odometry} \label{sec:leg_odometry}
\begin{figure}[t]
  \centering
  \includegraphics[width=0.7\linewidth]{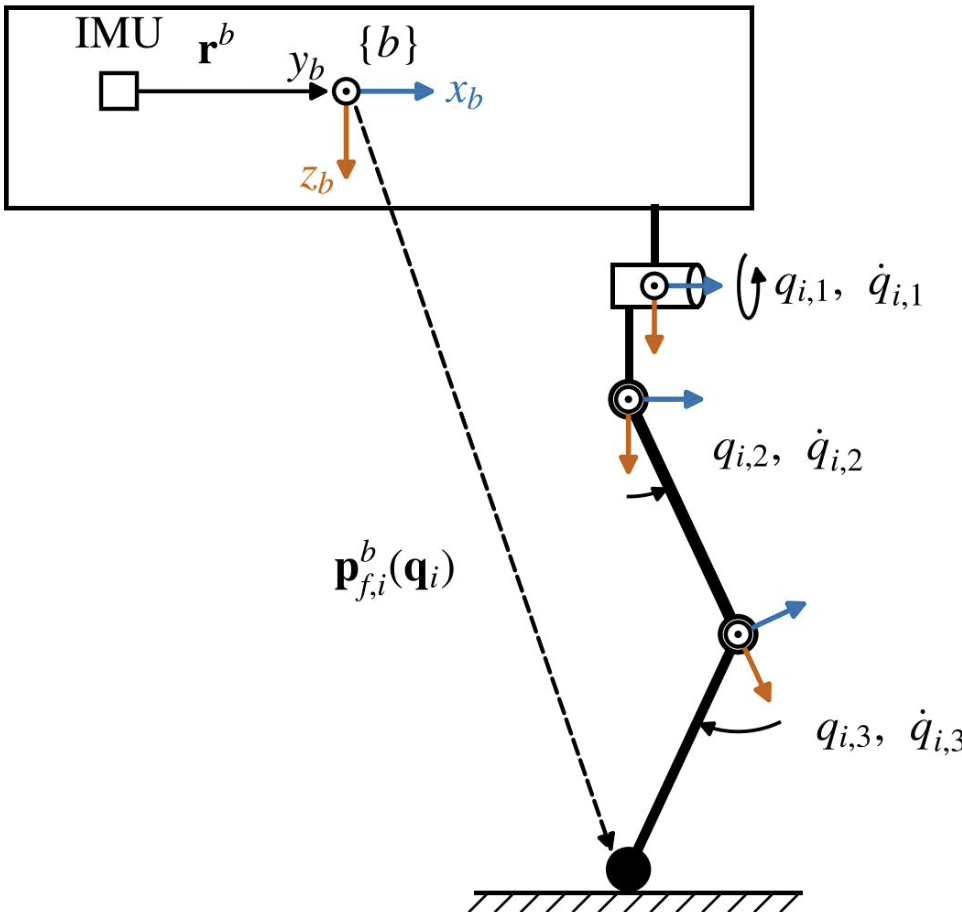}
  \caption{Leg $i$ with the body frame $\{b\}$ and a local frame at each joint. The joint angles are
  $q_{i,1}$, $q_{i,2}$, $q_{i,3}$, with rates $\dot{q}_{i,1}$, $\dot{q}_{i,2}$, $\dot{q}_{i,3}$.
  The foot position given by the forward kinematics is $\mathbf{p}^{b}_{f,i}(\mathbf{q}_i)$, and
  $\mathbf{r}^{b}$ is the IMU lever arm.}
  \label{fig:leg_f_kinematick}
\end{figure}

\noindent Leg odometry estimates the body motion from the kinematics of the legs that are in contact with the ground~\cite{nistico2025muse}. 
\noindent Figure~\ref{fig:leg_f_kinematick} shows one leg and its frames. Each leg $i$ has three
joints with angles $\mathbf{q}_i=[q_{i,1},\,q_{i,2},\,q_{i,3}]^{\top}$ and rates
$\dot{\mathbf{q}}_i$. The forward kinematics of the leg gives the foot position relative to the
center of mass, $\mathbf{p}^{b}_{f,i}(\mathbf{q}_i)$, with the Jacobian
$\mathbf{J}_i(\mathbf{q}_i)=\partial\mathbf{p}^{b}_{f,i}/\partial\mathbf{q}_i\in\mathbb{R}^{3\times3}$.\\
The foot position in the navigation frame is
\begin{equation}
  \mathbf{p}^{n}_{f,i} = \mathbf{p}^{n} + \mathbf{R}^{n}_{b}\left(\mathbf{r}^{b}
  + \mathbf{p}^{b}_{f,i}(\mathbf{q}_i)\right)
  \label{eq:foot_world}
\end{equation}
where $\mathbf{p}^{n}$ is the IMU position, $\mathbf{R}^{n}_{b}$ is the body-to-navigation
rotation, and $\mathbf{r}^{b}$ is the constant lever arm from the IMU to the center of mass of
the robot. The time derivatives of the rotation and of the foot position in the body frame are
$\dot{\mathbf{R}}^{n}_{b} = \mathbf{R}^{n}_{b}[\boldsymbol{\omega}^{b}\times]$ and
$\dot{\mathbf{p}}^{b}_{f,i} = \mathbf{J}_i(\mathbf{q}_i)\,\dot{\mathbf{q}}_i$, where
$\boldsymbol{\omega}^{b}$ is the body angular rate measured by the gyroscope.\\
Differentiating \eqref{eq:foot_world} with respect to time gives the foot velocity
\begin{equation}
  \dot{\mathbf{p}}^{n}_{f,i} = \mathbf{v}^{n}
  + \mathbf{R}^{n}_{b}\left(\mathbf{J}_i(\mathbf{q}_i)\,\dot{\mathbf{q}}_i
  + \boldsymbol{\omega}^{b}\times
  \bigl(\mathbf{r}^{b}+\mathbf{p}^{b}_{f,i}(\mathbf{q}_i)\bigr)\right)
  \label{eq:foot_vel}
\end{equation}
where $\mathbf{v}^{n}$ is the IMU velocity expressed in the navigation frame.

\noindent When leg $i$ is in stance and does not slip, its foot is stationary, thus,
$\dot{\mathbf{p}}^{n}_{f,i}=\mathbf{0}$. Solving \eqref{eq:foot_vel} for the velocity body frame, of leg $i$, expressed in the body frame, gives:
\begin{equation}
  \mathbf{v}^{b}_{i} = -\left(\mathbf{J}_i(\mathbf{q}_i)\,\dot{\mathbf{q}}_i
  + \boldsymbol{\omega}^{b}\times
  \bigl(\mathbf{r}^{b}+\mathbf{p}^{b}_{f,i}(\mathbf{q}_i)\bigr)\right)
  \label{eq:leg_vel}
\end{equation}

\subsection{Leg velocity measurement model} \label{sec:leg_meas}
\noindent The filter is updated using the body frame leg velocity measurement $\mathbf{z}_{k+1} = \mathbf{v}^{b}_{\mathrm{meas}}$, obtained from leg odometry \eqref{eq:leg_vel} or a neural network estimate. Since the filter tracks the navigation frame IMU velocity $\mathbf{v}^{n}$, each error-state sigma point is injected into the predicted nominal state $\hat{\mathbf{x}}_{k+1|k}$ and transformed to the body frame at the center of mass for $i = 0, \dots, 2L$:
\begin{equation}
\begin{aligned}
  \boldsymbol{\mathcal{Z}}_{i,k+1|k}
  &= \hat{\mathbf{R}}^{b}_{n}\left(\mathbf{I}_3 - [\boldsymbol{\phi}^{n}_{i}\times]\right)^{\top}
     \left(\hat{\mathbf{v}}^{n} + \delta\mathbf{v}^{n}_{i}\right) \\
  &\quad + \left(\boldsymbol{\omega}^{b} - \left(\hat{\mathbf{b}}_{g} + \delta\mathbf{b}_{g,i}\right)\right)\times\mathbf{r}^{b}
\end{aligned}
\label{eq:z_sigma}
\end{equation}
where $\delta\mathbf{v}^{n}_{i}$, $\boldsymbol{\phi}^{n}_{i}$, and $\delta\mathbf{b}_{g,i}$ are the velocity error, misalignment, and gyroscope bias error components of the $i$-th error-state sigma point, $\boldsymbol{\omega}^{b}$ is the body-frame gyroscope measurement, and $\mathbf{r}^{b}$ is the lever arm from the IMU to the center of mass. These transformed sigma points are then used to compute the predicted measurement and the innovation~\eqref{eq:Z}-\eqref{innovation}.

\begin{figure*}[h]
    \centering
    \includegraphics[width=1\linewidth]{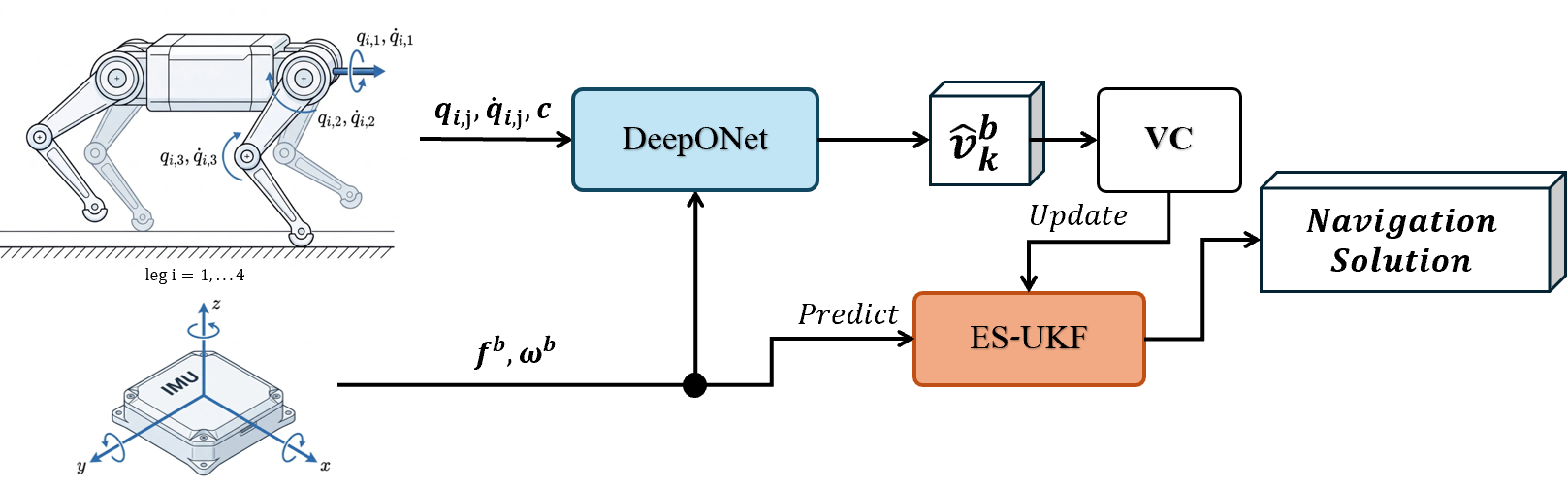}
    \caption{Overview of the proposed QR-DOV framework. The DeepONet estimates the body
    velocity $\hat{\mathbf{v}}^{b}_{k}$ from a window of joint angles, joint rates, foot contacts, and IMU measurements. If needed, the VC block sets small lateral and vertical velocities to zero, and the result updates the ES-UKF.}
    \label{fig:system_overview}
\end{figure*}

\section{Proposed Approach}\label{sec:ourpropsal}
\noindent We propose QR-DOV, a DeepONet-aided ES-UKF for external sensor-free navigation of legged robots, as presented in Figure~\ref{fig:system_overview}. The approach consists of three steps. First, a DeepONet estimates the body velocity $\hat{\mathbf{v}}^b_k$ from a one second window of joint positions, joint velocities, foot contacts, and IMU measurements. The branch network encodes each leg with a shared encoder and fuses the four legs with the body IMU through attention, and the trunk network encodes the normalized time $\tau \in [0,1]$ within the window, so the network represents the body velocity as a continuous function of time. The estimate at the end of the window ($\tau = 1$) replaces the leg-odometry velocity, whose error comes from foot slip, contact timing, and model errors, as the measurement to the velocity constraint (VC) block. Second, since the filter uses only this window-end estimate, the network is trained with a window-end Sobolev loss, which matches both the velocity and its acceleration over the last 10 outputs of the window. Third, the VC block sets the lateral and vertical DeepONet velocity components to zero when they are below a predefined threshold, before the ES-UKF update, without additional network parameters. 
\begin{figure}[H]
    \centering
    \includegraphics[width=0.8\linewidth]{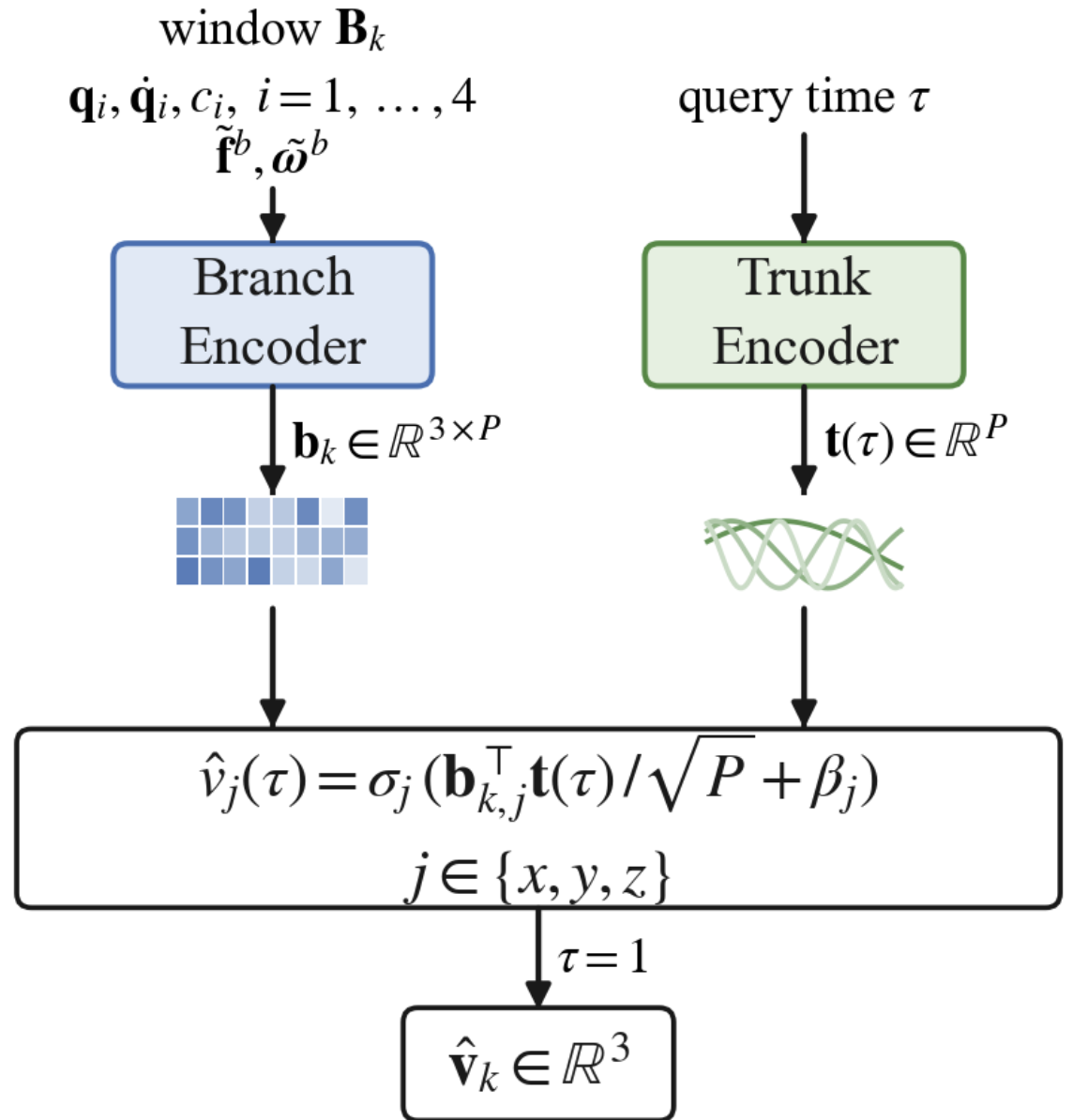}
    \caption{DeepONet architecture. The branch encoder maps the sensor window
    $\mathbf{B}_k$ to $\mathbf{b}_k$, and the trunk encoder maps the query time
    $\tau$ to $\mathbf{t}(\tau)$. Their product gives $\hat{v}_c(\tau)$, and
    its value at $\tau = 1$ is the regressed velocity vector $\hat{\mathbf{v}}_k$.}
    \label{fig:deeponet_schematic}
\end{figure}

\subsection{DeepONet Architecture} \label{sec:deeponet}
\noindent A general structure of DeepONet consists of two networks: a branch network, which encodes the input data, and a trunk network, which encodes the point at which the output is evaluated ~\cite{lu2021deeponet}. In our case the input is a sensor window and the evaluation point is a time $\tau \in [0,1]$ inside that window, where $\tau = 0$ is the oldest sample and $\tau = 1$ is the newest. The network therefore describes the body velocity as a continuous function of time over the window, as shown in Figure ~\ref{fig:deeponet_schematic}.
\subsubsection{Branch network:}
\begin{figure}[h]
\centering
\includegraphics[width=0.85\columnwidth]{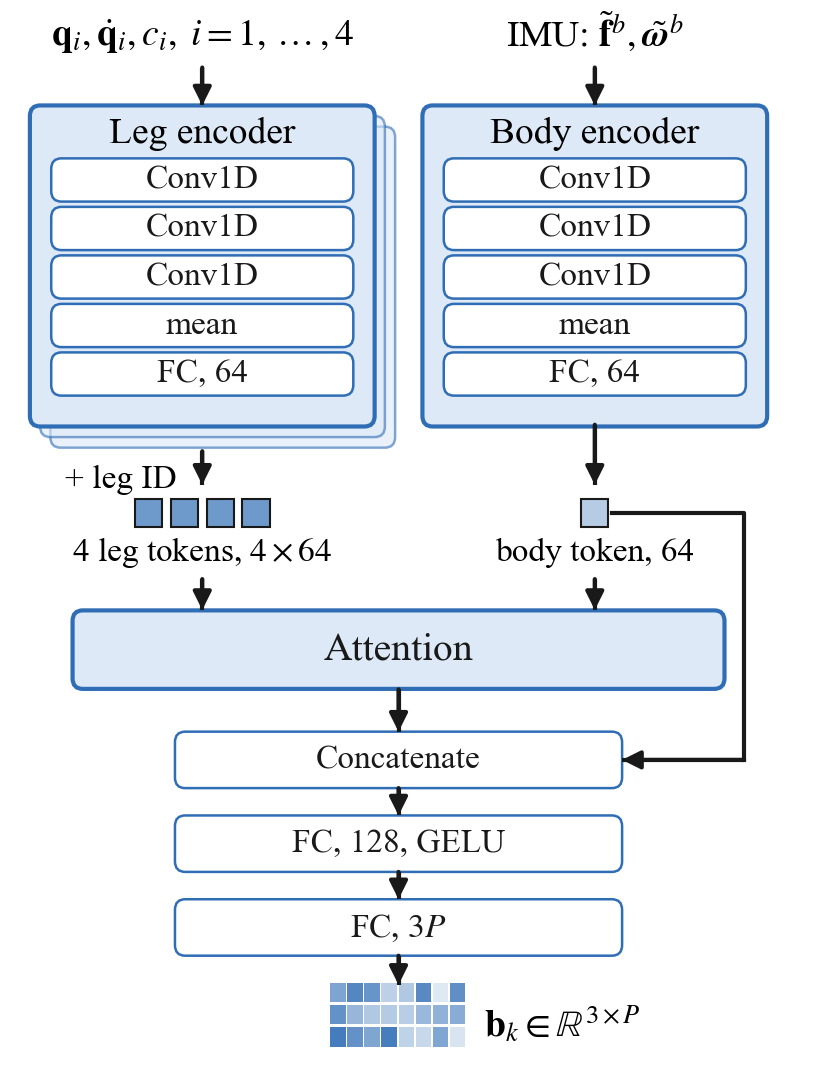}
\caption{ Branch encoder architecture. Leg and IMU windows are encoded into tokens, combined by attention, and mapped to $\mathbf{b}_k$ by two FC layers.}
\label{fig:branch_encoder}
\end{figure}

The branch input is the window $\mathbf{B}_k$, which holds:
\begin{equation}
  \mathbf{B}_k = \left\{ \mathbf{q}_{i},\ \dot{\mathbf{q}}_{i},\ c_{i},\  \tilde{\mathbf{f}}^b,\ \tilde{\boldsymbol{\omega}}^b  \right\} , i=1,...,4
  \label{eq:window}
\end{equation}
where $\mathbf{q}_{i}, \dot{\mathbf{q}}_{i} \in \mathbb{R}^3$ are the joint positions and rate of leg $i$, respectively,  $c_{i} \in \{0,1\}$ is its contact state, $\tilde{\mathbf{f}}^b\in \mathbb{R}^3$, is the measured specific force vector expressed in the body frame, and  $\tilde{\boldsymbol{\omega}}^b \in \mathbb{R}^3$ is the measured angular velocity vector expressed in the body frame.\\
\noindent The four legs share one encoder, which takes seven channels of each leg as input. It consists of three 1D convolutional layers with 64 channels, a kernel size of 5, and GELU activations (Table~\ref{tab:config}). The output is averaged over time and concatenated with the output of the newest sample. A fully connected (FC) layer then maps the result to a 64 dimensional leg token. A learned leg identifier is added to each token to tell the legs apart. A second encoder with the same structure turns the six IMU channels into a body token. An attention layer with four heads lets the body token weight the four leg tokens, giving more weight to useful legs, for example, those in stance. The attention output is concatenated with the body token and passed through two FC layers with 128 units and GELU activations. These outputs give the branch vectors $\mathbf{b}_{k} \in \mathbb{R}^{3\times P}$, with $P=64$, one for each axis $j \in \{x, y, z\}$, as shown in Figure.~\ref{fig:branch_encoder}.
\subsubsection{Trunk network:} 
\begin{figure}[H]
\centering
\includegraphics[width=0.5\columnwidth]{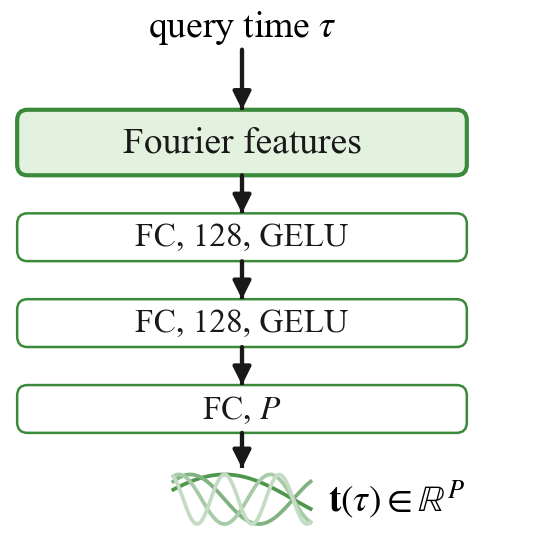}
\caption{Trunk encoder architecture. The query time $\tau$ is expanded with Fourier features and passes through three FC layers.}
\label{fig:trunk_encoder}
\end{figure}

\noindent The trunk takes only the time $\tau$ as input. Before it enters the network, $\tau$ is expanded with Fourier features. These features make it easier for the network to represent fast changes of the velocity in time. The resulting 33 values pass through three fully connected layers (128 and 128 units with GELU, then $P=64$ outputs), giving the trunk output $\mathbf{t}(\tau) \in \mathbb{R}^{P}$. Note that $P=64$ is the output dimension of both the trunk and the branch. The trunk encoder architecture is shown in Figure \ref{fig:trunk_encoder}.
\subsubsection{Output:} 
\noindent 
For each axis $j \in \{x, y, z\}$, the velocity is the dot product of the branch and trunk outputs, plus a learned offset:
\begin{equation}
  \hat{v}_j(\tau) = \sigma_j \left( \frac{\mathbf{b}_{k,j}^{\top}\, \mathbf{t}(\tau)}{\sqrt{P}} + \beta_j \right)
  \label{eq:deeponet_output}
\end{equation}
where $\beta_j$ is the learned offset,  $\sigma_j$, the standard deviation of the ground truth velocity on the training data, used to convert the result to unnormalized value. It is fixed before training and does not change at inference. The main parameters of the DeepONet architecture are summarized in Table~\ref{tab:config}.
\begin{table}[!htbp]
\centering
\caption{Model and training parameters.}
\label{tab:config}
\renewcommand{\arraystretch}{1.05}
\setlength{\tabcolsep}{2.5pt}
\resizebox{\columnwidth}{!}{%
\begin{tabular}{|l|l|c|c|}
\hline
\textbf{Category} & \textbf{Parameter} & \textbf{GrandTour (ANYmal-D)} & \textbf{Go2} \\
\hline
\multirow{3}{*}{Windowing}
  & Window size ($W$)              & \multicolumn{2}{c|}{50 (1.0 s)} \\ \cline{2-4}
  & Training stride                & \multicolumn{2}{c|}{5 (0.1 s)} \\ \cline{2-4}
  & Test stride                    & \multicolumn{2}{c|}{1 (0.02 s)} \\
\hline
\multirow{9}{*}{\shortstack[l]{Model\\(DeepONet)}}
  & Leg input features             & \multicolumn{2}{c|}{7 per leg ($\mathbf{q}_i, \dot{\mathbf{q}}_i, c_i$)} \\ \cline{2-4}
  & Body input features            & \multicolumn{2}{c|}{6 ($\tilde{\mathbf{f}}^{b}, \tilde{\boldsymbol{\omega}}^{b}$)} \\ \cline{2-4}
  & Temporal encoder               & \multicolumn{2}{c|}{3 conv. layers, kernel 5, dilations 1, 2, 4} \\ \cline{2-4}
  & Token size ($d$)               & \multicolumn{2}{c|}{64} \\ \cline{2-4}
  & Attention heads                & \multicolumn{2}{c|}{4} \\ \cline{2-4}
  & Trunk input                    & \multicolumn{2}{c|}{$\tau$} \\ \cline{2-4}
  & Trunk hidden layers            & \multicolumn{2}{c|}{2 $\times$ 128} \\ \cline{2-4}
  & Basis size ($P$)               & \multicolumn{2}{c|}{64} \\ \cline{2-4}
  & Trainable parameters           & \multicolumn{2}{c|}{191{,}235} \\
\hline
\multirow{7}{*}{Training}
  & Optimizer / loss               & \multicolumn{2}{c|}{AdamW / window-end Sobolev} \\ \cline{2-4}
  & Learning rate ($\eta$)         & \multicolumn{2}{c|}{$10^{-3}$} \\ \cline{2-4}
  & Weight decay                   & \multicolumn{2}{c|}{$10^{-4}$} \\ \cline{2-4}
  & Batch size                     & \multicolumn{2}{c|}{256} \\ \cline{2-4}
  & Epochs                         & 40 & 200 \\ \cline{2-4}
  & Loss samples ($M$ / $N$)       & \multicolumn{2}{c|}{10 / 6} \\ \cline{2-4}
  & Cross-validation folds         & 7 & 3 \\
\hline
\end{tabular}%
}
\end{table}
\subsection{Training DeepONet} \label{sec:training}
\noindent The network is trained on windows of 1s. Since the inputs are sampled at
50Hz, each window contains 50 samples. We use a window-end loss: the loss
is computed only on the last $M=10$ samples of each window (the last 0.2s),
rather than on the whole window. 
On these samples, we use a Sobolev loss \cite{czarnecki2017sobolev}, which compares both the velocity and its
rate of change with the corresponding ground truth values:
\begin{equation}
\mathcal{L} =
\frac{1}{M} \sum_{i,j} \frac{|\hat v_{j,i} - v_{j,i}|}{\sigma_j}
+ \frac{1}{N} \sum_{i,j} \frac{|\Delta \hat v_{j,i} - \Delta v_{j,i}|}{\sigma_{a,j}}
\label{eq:loss}
\end{equation}
where $j \in \{x, y, z\}$ is the axis, $i$ runs over the last $M=10$ samples of
window $k$, the acceleration term uses the $N=6$ of these samples, and the central difference is
\begin{equation}
 \Delta v_j = (v_{j+2} - v_{j-2}) / (4\,\Delta t)   
\end{equation}
where $\Delta t$ is the difference in time.\\
The central difference is computed in the same way for the prediction
and for the ground truth. The motivation of using samples two steps apart, rather than adjacent
samples, is to ensure a smoother acceleration result. The first term in \eqref{eq:loss} fits the velocity, and the
second makes the prediction follow the changes of the true velocity, which also
reduces noise. Each term is normalized by the standard deviation of the
ground-truth velocity ($\sigma_j$) or acceleration ($\sigma_{a,j}$) in the
training data, so that all axes have a similar weight. The training parameters, including the optimizer, learning rate, batch size, and number of epochs, are listed in Table~\ref{tab:config}.
\subsection{Velocity Constraint} \label{sec:vc}
\noindent Unlike wheeled vehicles, legged robots can move sideways and up and down, so the
classic non-holonomic constraint ($v_y = v_z = 0$) does not hold.
However, when the robot stands or walks straight, its true lateral and vertical
velocities are close to zero, and the small values the network predicts there
are mostly noise. We therefore apply a VC to the network output. When the lateral or the vertical velocity is below its threshold, that component is set to zero, otherwise the prediction is kept:
\begin{equation}
\hat{\mathbf{v}}_k^{\mathrm{b,VC}} =
\begin{cases}
[\hat v_x,\ 0,\ 0]^\top, & \text{if } |\hat v_y| < \epsilon_y \text{ and } |\hat v_z| < \epsilon_z,\\[2pt]
[\hat v_x,\ 0,\ \hat v_z]^\top, & \text{if } |\hat v_y| < \epsilon_y ,\\[2pt]
[\hat v_x,\ \hat v_y,\ 0]^\top, & \text{if } |\hat v_z| < \epsilon_z ,\\[2pt]
\hat{\mathbf{v}}^b_k, & \text{otherwise,}
\end{cases}
\label{eq:vc}
\end{equation}
where $\epsilon_y$ and $\epsilon_z$ are the velocity thresholds. The forward velocity $\hat{v}_x$ remains unchanged. The VC contains no learned parameters and is excluded during training. The VC is applied only at inference between the network and the ES-UKF, and not part of the DeepONet training process. \\
%
\section{Analysis and results}\label{sec:results}
\subsection{Datasets}\label{sec:datasets}

\noindent To evaluate the proposed approach, we used two, publicly available, real world datasets recorded with two different quadruped robots.
\begin{enumerate}
    \item \textbf{GrandTour dataset:} The GrandTour dataset~\cite{frey2026grandtour}
    was collected with an ANYbotics ANYmal-D quadruped~\cite{hutter2016anymal}. We use the robot's joint states (joint angles, joint velocities and foot contacts) and its body IMU, all at 400Hz, and the STIM320 IMU of the payload~\cite{stim320} at
    500Hz. The ground truth is the post-processed, tightly coupled GNSS/INS solution
    of a NovAtel CPT7 receiver~\cite{novatel_cpt7}. it is used only as reference. We use 20 trajectories recorded at seven sites in indoor, urban and natural environments, with a total length of 5km and a total duration of approximately 215 minutes.
    \item \textbf{Go2 dataset:} The Go2 dataset~\cite{go2_dataset} was collected
    with a Unitree Go2 quadruped~\cite{unitree_go2} at DFKI RIC in Bremen. The
    robot's IMU, joint states and foot contacts are recorded at 1kHz, and a Vicon
    motion-capture system~\cite{vicon} provides the ground-truth pose at about
    110Hz. We use the nine indoor trajectories, which include trotting and adaptive
    gaits on a flat floor and on stones, with a total length of approximately
    680m and a total duration of approximately 34~minutes.
\end{enumerate}

\noindent For both robots, all inputs are resampled to 50Hz, so the network outputs velocity estimates at 50Hz while the ES-UKF prediction step runs at 100Hz.



\subsection{Cross-Validation }\label{sec:crossval}

\noindent All networks are evaluated with cross-validation, so every test trajectory was not used for training. Each fold is held out once as the test set. The networks are trained from scratch on the remaining folds, and the procedure is repeated for every fold.

\begin{enumerate}
    \item \textbf{GrandTour:} The test sites are labeled A--G, and we hold out one site at a time.
  Trajectories recorded at the same site share terrain and surroundings, so splitting by site
  tests the network in an environment it has never seen.
  Table~\ref{tab:folds_grandtour} lists the test folds with its length and duration,
  and the amount of training data time.

  \item \textbf{Go2:} The nine trajectories are split into three folds of three trajectories
  each. Each fold contains trajectories from both recording days, with different gaits and
  terrains. Table~\ref{tab:folds_go2} lists the test data of each fold with its length and
  duration, and the amount of training data time for each test set.
\end{enumerate}


\begin{table}[h]
\centering
\caption{GrandTour cross-validation folds (leave-one-site-out).}
\label{tab:folds_grandtour}
\footnotesize
\setlength{\tabcolsep}{3pt}
\begin{tabular}{|c|c|c|c|c|c|}
\hline
\textbf{Fold} & \textbf{Test} & \textbf{No. test traj.} & \textbf{Length} & \textbf{Test time} & \textbf{Training time} \\
 & \textbf{site} & & \textbf{[m]} & \textbf{[min]} & \textbf{[min]} \\
\hline
1 & A & 2 & 400 & 13.6 & 201.8 \\
\hline
2 & B & 6 & 639 & 24.6 & 190.8 \\
\hline
3 & C & 2 & 539 & 16.3 & 199.1 \\
\hline
4 & D & 1 & 130 & 3.4  & 212.0 \\
\hline
5 & E & 3 & 835 & 28.6 & 186.8 \\
\hline
6 & F & 3 & 691 & 21.0 & 194.4 \\
\hline
7 & G & 3 & 498 & 20.2 & 195.2 \\
\hline
\multicolumn{2}{|c|}{Total} & 20 & 3732 & 127.8 & 1380.1 \\
\hline
\end{tabular}
\end{table}


\begin{table}[h]
\centering
\caption{Go2 cross-validation folds}
\label{tab:folds_go2}
\footnotesize
\setlength{\tabcolsep}{3pt}
\begin{tabular}{|c|c|c|c|c|c|}
\hline
\textbf{Fold} & \textbf{Test} & \textbf{No. test traj.} & \textbf{Length} & \textbf{Test time} & \textbf{Training time} \\
 & \textbf{runs} & & \textbf{[m]} & \textbf{[min]} & \textbf{[min]} \\
\hline
1 & L1, L4, L7 & 3 & 260 & 12.1 & 21.9 \\
\hline
2 & L2, L5, L8 & 3 & 160 & 9.7  & 24.3 \\
\hline
3 & L3, L6, L9 & 3 & 252 & 12.2 & 21.8 \\
\hline
\multicolumn{2}{|c|}{Total} & 9 & 672 & 34.0 & 68\\
\hline
\end{tabular}
\end{table}

\subsection{Comparison with other Methods}
\label{sec:comparison}

\noindent To evaluate the proposed approach, we compare four methods. All of them
use the same ES-UKF described in Section~\ref{sec:pro}. The
methods differ only in the source of this velocity measurement. All
methods start from the same initial pose and use none of them uses external sensors.
\begin{enumerate}
    \item \textbf{Leg odometry (LO)}: The baseline, in which the body velocity \eqref{eq:leg_vel}, is
    computed from the forward kinematics of the legs in contact with the ground,
    using the joint angles, the joint velocities and the gyroscope.
    \item \textbf{Youm NMN (NMN)}: The neural measurement network of Youm ~\cite{youm2024legged}, a recurrent network that estimates the body
    velocity from the joint states and the IMU. We reimplemented it with the
    original settings and trained it on the same data and folds as on all other networks.
    \item \textbf {VelDeepONet (ours)}: Our proposed DeepONet, which estimates the body velocity
    from the window of leg and IMU measurements, as described in
    Section~\ref{sec:deeponet}, trained with the window-end Sobolev loss of
    Section~\ref{sec:training}.
    \item \textbf {QR-DOV (ours)}: The proposed VelDeepONet followed by the velocity
    constraint of Section~\ref{sec:vc}, setting  the lateral or the vertical velocity to zero if they are below its threshold, before the ES-UKF update.
\end{enumerate}



\subsection{Performance Metrics}
\noindent To evaluate the proposed approach, we use two performance metrics:
\begin{enumerate}
    \item \textbf{Position root mean square error (PRMSE)}: The PRMSE compares the
    estimated 3D position of the robot in the navigation frame with the ground 
    truth along the entire trajectory:
    \begin{equation} \label{eq:prmse}
    \text{PRMSE } = \sqrt{\frac{1}{K} \sum_{k=1}^{K} \|\mathbf{p}_k-\hat{\mathbf{p}}_k\|^{2}}
    \end{equation}
    where $\hat{\mathbf{p}}_k$ is the estimated 3D position at time step $k$,
    $\mathbf{p}_k$ is the ground truth position, and $K$ is the number of time steps.
    \item \textbf{Total distance error (TDE)}: The TDE is the position error at the
    end of the trajectory, divided by the total distance travelled by the robot:
    \begin{equation} \label{eq:tde}
    \text{TDE (\%)} = \frac{\|\mathbf{p}_K-\hat{\mathbf{p}}_K\|}{D} \times 100
    \end{equation}
    where $D$ is the total distance travelled, computed from the ground truth trajectory.
\end{enumerate}

\subsection{Grandtour Dataset Results}
\begin{figure}[h]
    \centering
    \includegraphics[width=1\linewidth]{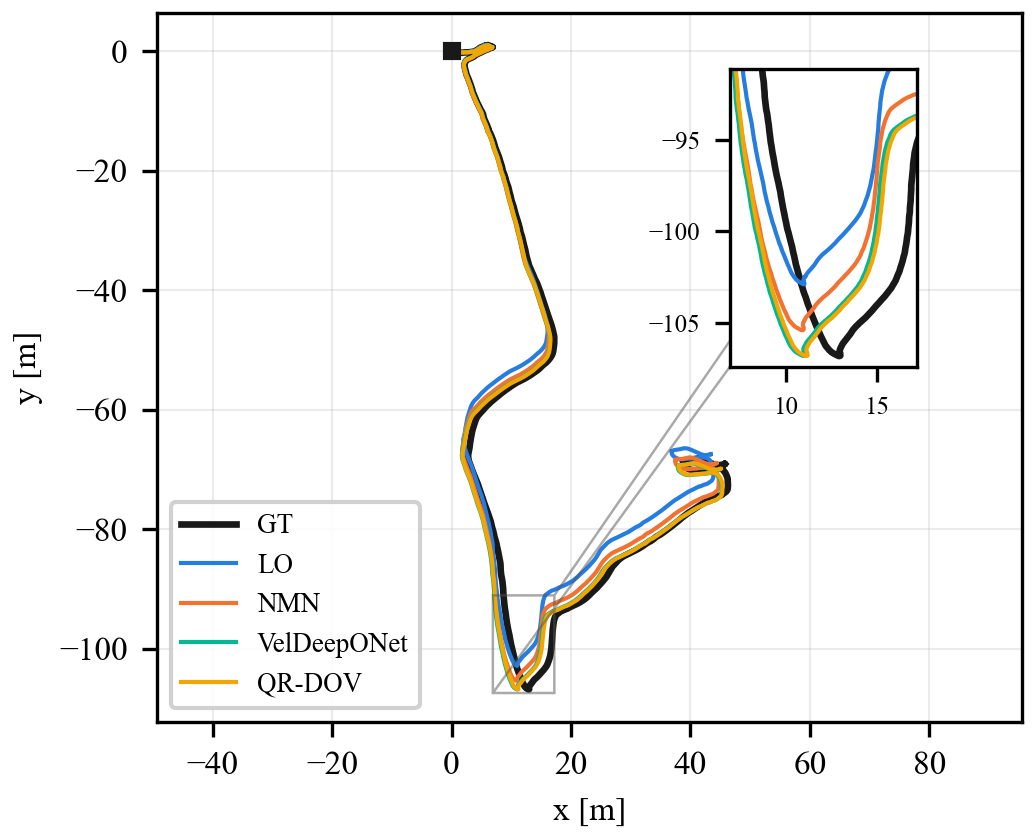}
    \caption{An example trajectory from fold 1 showing the horizontal plane of the four approaches and the ground truth trajectory. The black square
    marks the start.}
    \label{fig:traj_grandtour_A}
\end{figure}

\begin{figure}[h]
    \centering
    \includegraphics[width=1\linewidth]{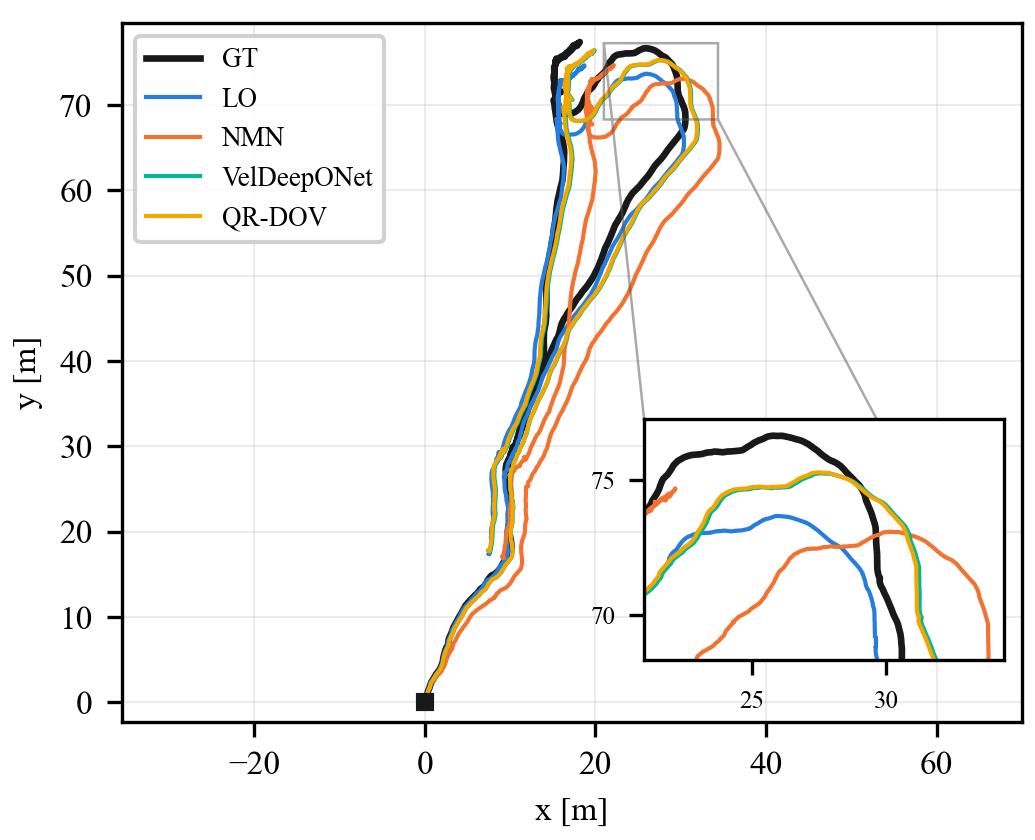}
    \caption{An example trajectory from fold 6 showing the horizontal plane of the four approaches and the ground truth trajectory. The black square
    marks the start.}
    \label{fig:traj_grandtour_F}
\end{figure}

\noindent We set the velocity constraint parameters of \eqref{eq:vc} to $\epsilon_y = 0.04\,\text{m/s}$ and $\epsilon_z = 0.02\,\text{m/s}$. These thresholds were tuned by trial and error on the Grandtour cross-validation trajectories and applied unchanged to the Go2 dataset. \\
\noindent Table~\ref{tab:grandtour_prmse} presents the PRMSE of each method per test fold. QR-DOV achieves the
lowest PRMSE in every fold, with an average of 1.25m, compared with 2.42m
(LO), 1.75m (NMN), and 1.30m (VelDeepONet). It is more accurate than NMN on 19 of
the 20 trajectories. The largest errors of all methods occur in folds 6 and 7.
In fold 6, NMN is less accurate than leg odometry, while both VelDeepONet and QR-DOV
remain below it. 
\begin{table}[!htbp]
\centering
\caption{PRMSE [m] per fold on the GrandTour dataset (20 trajectories)}
\footnotesize
\setlength{\tabcolsep}{4pt}
\renewcommand{\arraystretch}{0.95}
\begin{tabular}{|c|c|c|c|c|}
\hline
\textbf{Fold} & \textbf{LO} & \textbf{NMN} & \textbf{VelDeepONet} & \textbf{QR-DOV} \\ \hline
1 & 2.08 & 1.62 & 1.45 & \textbf{1.28} \\ \hline
2 & 1.76 & 0.96 & 0.72 & \textbf{0.69} \\ \hline
3 & 2.49 & 1.54 & 1.42 & \textbf{1.34} \\ \hline
4 & 1.85 & 1.31 & 1.05 & \textbf{1.01} \\ \hline
5 & 2.68 & 1.56 & \textbf{1.04} & \textbf{1.04} \\ \hline
6 & 2.41 & 2.74 & 1.94 & \textbf{1.88} \\ \hline
7 & 3.90 & 2.90 & 1.97 & \textbf{1.94} \\ \hline
\textbf{Average} & 2.42 & 1.75 & 1.30 & \textbf{1.25} \\ \hline
\end{tabular}
\label{tab:grandtour_prmse}
\end{table}
\noindent Table \ref{tab:grandtour_tde} presents the TDE on the same fold. As seen from the table, QR-DOV achieves the
lowest TDE in six of the seven folds, with an average of 1.18\%, compared with
2.26\% (LO), 1.58\% (NMN), and 1.22\% (VelDeepONet). The exception is fold 4, a single
trajectory, where leg odometry ends closer to the GT (1.01\% compared with
1.11\%). QR-DOV is more accurate than NMN on 19 of the 20 trajectories.
\begin{table}[!htbp]
\centering
\caption{TDE [\%] per fold on the GrandTour dataset. The average is over the 20 trajectories.}
\footnotesize
\setlength{\tabcolsep}{4pt}
\renewcommand{\arraystretch}{0.95}
\begin{tabular}{|c|c|c|c|c|}
\hline
\textbf{Fold} & \textbf{LO} & \textbf{NMN} & \textbf{VelDeepONet} & \textbf{QR-DOV} \\ \hline
1 & 1.08 & 1.04 & 1.03 & \textbf{0.88} \\ \hline
2 & 2.86 & 1.31 & 1.03 & \textbf{1.00} \\ \hline
3 & 0.87 & 0.77 & 0.73 & \textbf{0.69} \\ \hline
4 & \textbf{1.01} & 1.23 & 1.18 & 1.11 \\ \hline
5 & 1.10 & 0.74 & 0.55 & \textbf{0.54} \\ \hline
6 & 1.57 & 1.49 & 1.32 & \textbf{1.28} \\ \hline
7 & 5.07 & 4.04 & 2.63 & \textbf{2.62} \\ \hline
\textbf{Average} & 2.26 & 1.58 & 1.22 & \textbf{1.18} \\ \hline
\end{tabular}
\label{tab:grandtour_tde}
\end{table}
\noindent
Figs.~\ref{fig:traj_grandtour_A} and~\ref{fig:traj_grandtour_F} show the
horizontal trajectories of two GrandTour trajectories. In the trajectory from
fold 6, NMN drifts several meters to the side of the ground truth on the way out and at
the far turn, while QR-DOV stays closest to the ground truth. The inset enlarges this
turn. In the trajectory from fold 1, the difference appears at the bottom turn,
shown in the inset.

\subsection{Go2 Dataset Results}

\noindent Table~\ref{tab:go2_prmse} presents the PRMSE of each method per test fold. As evident from the table, QR-DOV achieves the lowest PRMSE in all three sets, with an average of 0.92m, compared with 1.52m
(LO), 1.22m (NMN), and 0.95m (VelDeepONet). It is more accurate than NMN on 8 of
the 9 trajectories.
\begin{table}[!htbp]
\centering
\caption{PRMSE [m] per fold on the Go2 dataset. The average is over the 9 trajectories.}
\footnotesize
\setlength{\tabcolsep}{4pt}
\renewcommand{\arraystretch}{0.95}
\begin{tabular}{|c|c|c|c|c|}
\hline
\textbf{Fold} & \textbf{LO} & \textbf{NMN} & \textbf{VelDeepONet} & \textbf{QR-DOV} \\ \hline
1 & 1.86 & 1.62 & 1.19 & \textbf{1.14} \\ \hline
2 & 1.05 & 0.74 & 0.60 & \textbf{0.59} \\ \hline
3 & 1.65 & 1.30 & 1.07 & \textbf{1.04} \\ \hline
\textbf{Average} & 1.52 & 1.22 & 0.95 & \textbf{0.92} \\ \hline
\end{tabular}
\label{tab:go2_prmse}
\end{table}
\noindent
Table~\ref{tab:go2_tde} presents the TDE on the same folds. As shown in the table, QR-DOV achieves the lowest
TDE in folds 1 and 3, while in fold 2 VelDeepONet without the VC is slightly lower
(1.93\% compared with 1.98\%). The average TDE of QR-DOV is 1.93\%, compared
with 3.07\% (LO), 2.44\% (NMN), and 2.00\% (VelDeepONet). It is more accurate than NMN
on 7 of the 9 trajectories.
\begin{table}[!htbp]
\centering
\caption{TDE [\%] per fold on the Go2 dataset. The average is over the 9 trajectories.}
\footnotesize
\setlength{\tabcolsep}{4pt}
\renewcommand{\arraystretch}{0.95}
\begin{tabular}{|c|c|c|c|c|}
\hline
\textbf{Fold} & \textbf{LO} & \textbf{NMN} & \textbf{VelDeepONet} & \textbf{QR-DOV} \\ \hline
1 & 3.50 & 3.04 & 2.29 & \textbf{2.11} \\ \hline
2 & 2.99 & 2.26 & \textbf{1.93} & 1.98 \\ \hline
3 & 2.72 & 2.02 & 1.77 & \textbf{1.70} \\ \hline
\textbf{Average} & 3.07 & 2.44 & 2.00 & \textbf{1.93} \\ \hline
\end{tabular}
\label{tab:go2_tde}
\end{table}

\begin{figure}[h]
    \centering
    \includegraphics[width=1\linewidth]{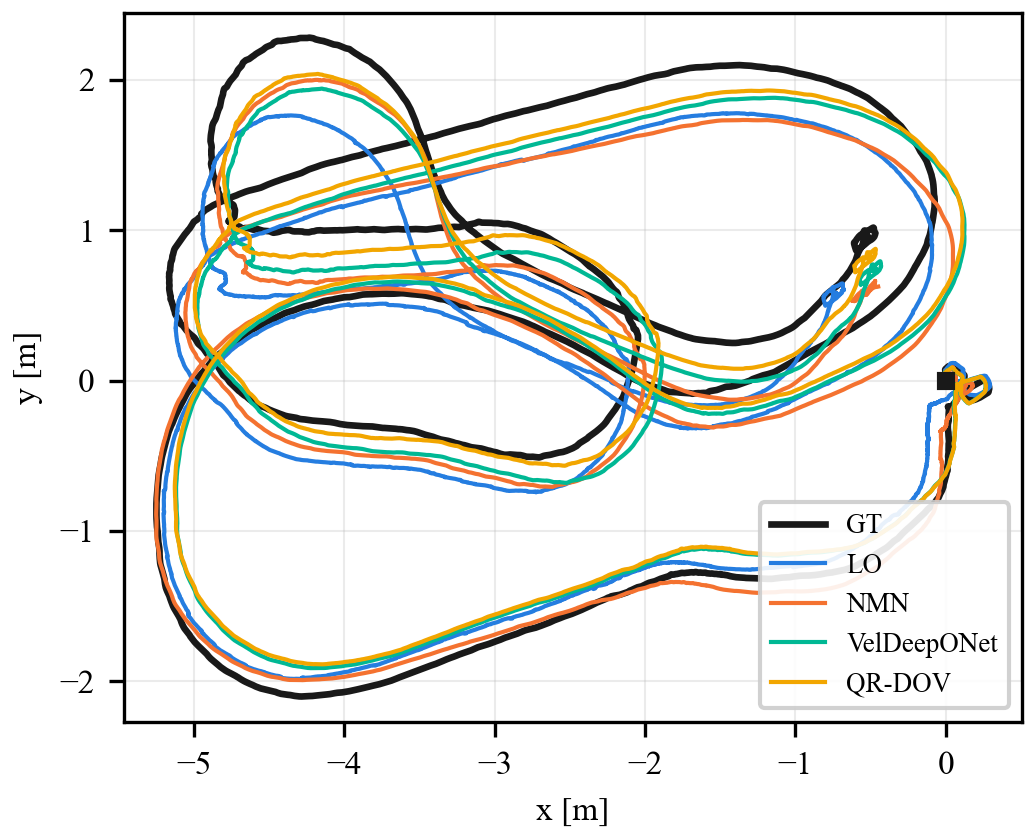}    \caption{Trajectory L6 from fold 3 showing the horizontal plane of the four approaches and the ground truth trajectory. The black square marks
    the start.}
    \label{fig:traj_go2_L6}
\end{figure}

\begin{figure}[h]
    \centering
    \includegraphics[width=1\linewidth]{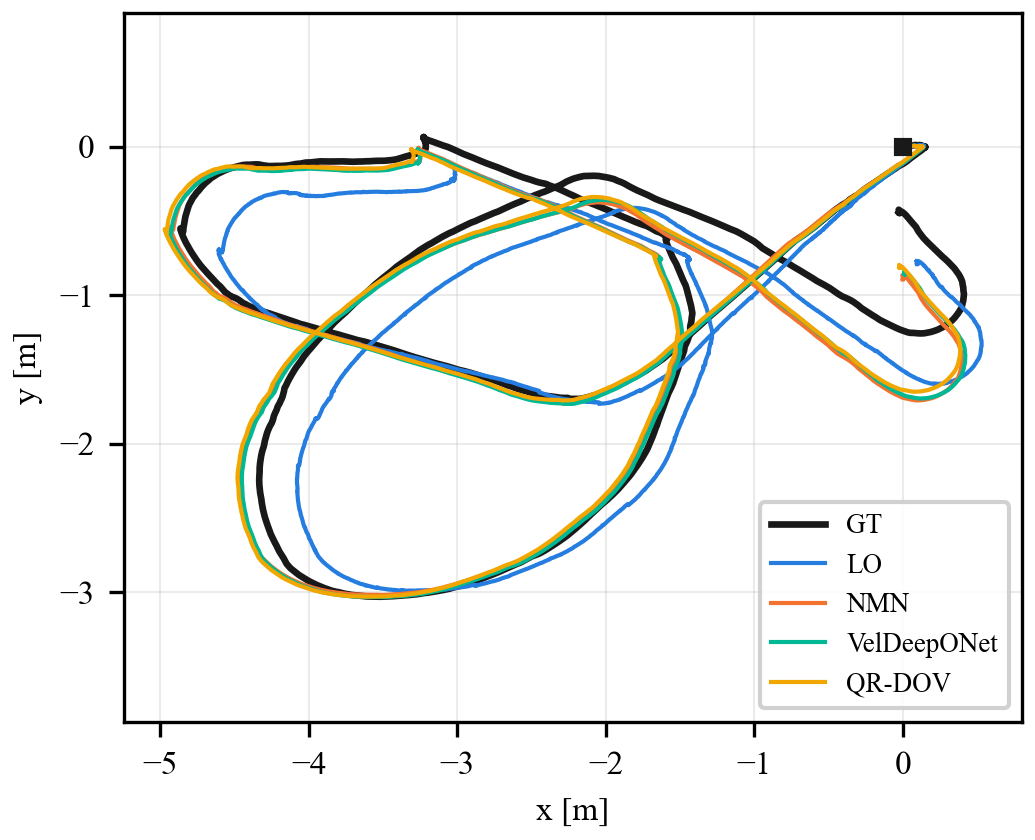}

    \caption{Trajectory L1 from fold 1 showing the horizontal plane of the four approaches and the ground truth trajectory. The black square marks
    the start.}
    \label{fig:traj_go2_L1}
\end{figure}

 Figs.~\ref{fig:traj_go2_L6} and~\ref{fig:traj_go2_L1}
show the horizontal trajectories of two Go2 runs.

\begin{table*}[!t]
\centering
\caption{Improvement of our VelDeepONet and QR-DOV over the baseline methods.}
\footnotesize
\renewcommand{\arraystretch}{1.1}
\begin{tabularx}{\textwidth}{|c|*{8}{>{\centering\arraybackslash}X|}}
\hline
 & \multicolumn{4}{c|}{\textbf{VelDeepONet Improvement [\%]}} & \multicolumn{4}{c|}{\textbf{QR-DOV [\%]}} \\ \hline
 & \multicolumn{2}{c|}{\textbf{PRMSE}} & \multicolumn{2}{c|}{\textbf{TDE}} & \multicolumn{2}{c|}{\textbf{PRMSE}} & \multicolumn{2}{c|}{\textbf{TDE}} \\ \hline
\textbf{Dataset} & \textbf{LO} & \textbf{NMN} & \textbf{LO} & \textbf{NMN} & \textbf{LO} & \textbf{NMN} & \textbf{LO} & \textbf{NMN} \\ \hline
\textbf{GrandTour} & 46.54 & 25.88 & 46.19 & 22.85 & 48.50 & 28.60 & 47.94 & 25.36 \\ \hline
\textbf{Go2}       & 37.23 & 21.89 & 34.88 & 18.01 & 39.26 & 24.41 & 37.15 & 20.87 \\ \hline
\textbf{Average}   & \textbf{41.89} & \textbf{23.88} & \textbf{40.53} & \textbf{20.43} & \textbf{43.88} & \textbf{26.50} & \textbf{42.55} & \textbf{23.12} \\ \hline
\end{tabularx}
\label{tab:improvement_comparison}
\end{table*}
\subsection{Summary}
\noindent Using real-world data from two quadruped robots, we demonstrate that
QR-DOV achieves the lowest average PRMSE on both datasets, surpassing LO and
NMN (\ref{tab:improvement_comparison}). Averaged over the two datasets, QR-DOV improved the PRMSE by 43.88\%
relative to LO and by 26.50\% relative to NMN, and the TDE by 42.55\% and
23.12\%, respectively. The VC itself contributes an improvement of 3.45\% in
PRMSE and 3.37\% in TDE over VelDeepONet. 
%
%
\section{Conclusions}\label{sec:conclosuion}
\noindent This paper presents QR-DOV, a DeepONet-aided framework, for legged robots, that provides velocity updates to the navigation unscented Kalman filter without using any external sensors. Its VelDeepONet estimates the body velocity from a short window of joint states, foot contacts, and IMU measurements. The network is trained with a window-end Sobolev loss, which matches both the velocity and its rate of change at the end of the window. The network output is passed in the VC model that sets the lateral and
vertical velocities to zero when they are below a predefined threshold. The velocity vector is then used as update in the ES-UKF.\\
\noindent The approach was evaluated on two quadruped robots, using
cross-validation. On both
datasets, QR-DOV achieved the lowest average position error.
Averaged over the two datasets, it improved the PRMSE by 43.88\% relative to
LO and by 26.50\% relative to the NMN, and the TDE by 42.55\% and 23.12\%, respectively.\\
%
\noindent Although QR-DOV has presented state-of-the-art performance, as any dead-reckoning approach, without an absolute heading reference the yaw error is unobservable and the
horizontal error grows with the traveled distance. In addition, the VC
contributes only 3.45\% to the overall accuracy. \\
\noindent
Future work can learn the VC thresholds from data instead of setting them by hand (as a constant value), adapt the measurement noise of the filter to the network's confidence, and evaluate the method on
additional quadruped datasets and terrains.\\
\noindent 
These findings establish that accurate and reliable state estimation for legged robots is attainable exclusively through onboard proprioceptive sensing, reducing the need for GNSS, cameras, or LiDAR. By eliminating dependencies on external perception, this capability enables sustained autonomous operation in visually degraded, featureless, or signal-denied environments such as smoke-filled disaster zones and subterranean networks, where conventional exteroceptive modalities are severely compromised. To conclude, the proposed methodology provides a resilient navigational framework for deploying legged platforms in safety-critical field applications, ranging from search and rescue to hazardous industrial inspection.
\bibliographystyle{IEEEtran}
\bibliography{bio}

\end{document}